\documentclass{article}

\usepackage{microtype}
\usepackage{graphicx}
\usepackage{subcaption}
\usepackage{booktabs}
\usepackage{amsmath,amssymb}
\usepackage{algpseudocode}
\usepackage{makecell}

\usepackage{hyperref}
\DeclareMathOperator*{\argmin}{arg\,min}

\makeatletter
\@namedef{ver@algorithmic.sty}{}
\makeatother

\usepackage[preprint]{icml2027}

\usepackage{amsmath}
\usepackage{amssymb}
\usepackage{mathtools}
\usepackage{amsthm}

\usepackage[capitalize,noabbrev]{cleveref}

\theoremstyle{plain}

\theoremstyle{definition}

\theoremstyle{remark}

\usepackage{multirow}
\usepackage{array}
\usepackage{nicefrac}
\usepackage{xcolor}

\hypersetup{
  colorlinks=true,
  linkcolor={red!50!black},
  filecolor=magenta,
  urlcolor={blue!80!black},
  citecolor={blue!50!black},
}

\usepackage{pifont}
\newcommand{\cmark}{\ding{51}}
\newcommand{\xmark}{\ding{53}}

\hypersetup{pdfsubject={}}
\renewcommand{\today}{December 30, 2026}

\icmltitlerunning{Bayesian Optimization for Full Scaling Analysis of Foundation Models}

\begin{document}
\hypersetup{pdfsubject={}}

\twocolumn[
  \icmltitle{Bayesian Optimization for Full Scaling Analysis of Foundation Models}

  \begin{icmlauthorlist}
    \icmlauthor{Nastaran Alipour}{uni,eliza}
    \icmlauthor{Donat Sinani}{uni}
    \icmlauthor{Johannes Hog}{uni}
    \icmlauthor{Steven Adriaensen}{uni}
    \\ %
    \icmlauthor{Jenia Jitsev}{jsc,LAION}
    \icmlauthor{Frank Hutter}{prior,ellis,uni}
    \icmlauthor{Danny Stoll}{uni}
  \end{icmlauthorlist}

  \icmlaffiliation{uni}{University of Freiburg}
  \icmlaffiliation{eliza}{Zuse School ELIZA}
  \icmlaffiliation{jsc}{J\"ulich Supercomputing Centre, Research Center J\"ulich}
  \icmlaffiliation{LAION}{LAION}
  \icmlaffiliation{prior}{Prior Labs}
  \icmlaffiliation{ellis}{ELLIS Institute T\"ubingen}

  \icmlcorrespondingauthor{Danny Stoll}{stolld@cs.uni-freiburg.de}

  \icmlkeywords{Bayesian Optimization, Scaling Analysis}

  \vskip 0.3in
]

\printAffiliationsAndNotice{}

\begin{abstract}
Large training runs of foundation models are too expensive to tune directly, so how to scale and how to set every hyperparameter has to be extrapolated from smaller runs. Scaling laws and the prescriptions derived from them only cover a part of this: the loss, and the split of compute between model size and data size. Extrapolating the complete configuration, which we refer to as \emph{full scaling analysis}, has received little attention, and, to the best of our knowledge, the only existing algorithm for it does not consistently outperform random search. In this work, we introduce ScAn-BO, a Bayesian optimization (BO) algorithm for full scaling analysis that combines a joint probabilistic model of scale parameters and hyperparameters, a prior on how the loss and the optimum change with compute, and an acquisition function that selects the runs most informative about the optimum at the target scale. Further, to evaluate beyond language and vision-language models, we introduce ScAn-Bench-TFM, the first surrogate benchmark for scaling tabular foundation models. Extrapolating to $20\times$ the compute of the largest observed run, ScAn-BO sets the state of the art across all three model families, with the best average rank at every search budget and up to $5.9\times$ lower regret than the best baseline.
\end{abstract}

\section{Introduction}
\label{sec:introduction}

Before launching a large training run of a foundation model, practitioners have to decide how to scale and how to set every hyperparameter. Tuning these choices at the target scale is prohibitively expensive~\cite{yang-neurips21a}, as it takes many runs, while a single one can use up most of the compute budget. At the same time, the stakes are high, as these models improve predictably with scale~\cite{kaplan-arxiv20a,hoffmann-neurips22a}, and progress in machine learning is increasingly driven by such runs. Informing these decisions is the goal of \emph{scaling analysis} (ScAn): to acquire data from affordable runs at smaller scales, and extrapolate from it to the target scale~\cite{sermaxhaj-neurips26a}.

\begin{table*}[t]
  \caption{Comparison of ScAn-BO and representative approaches that extrapolate to larger scales, grouped by whether they address parts of scaling analysis or full scaling analysis. The upper block shows which extrapolation settings they cover, and the other two show the desiderata D1 to D4 for full scaling analysis algorithms (\cref{sec:desiderata}).
  A \cmark{} indicates that the method satisfies the criterion; a \textcolor{red!75!black}{\xmark}{} indicates it does not; (\cmark) denotes partial fulfillment or fulfillment with additional assumptions; and -- denotes that no evaluation exists.
  RS + Power Law denotes random search with a separate power law fit for each extrapolated quantity, and serves as the simple baseline in the last row.}
  \label{tab:related_work}
  \centering
  \fontsize{8}{9.6}\selectfont
  \setlength{\tabcolsep}{2pt}
  \begin{tabular}{@{}l>{\centering\arraybackslash}p{0.49in}>{\centering\arraybackslash}p{0.41in}>{\centering\arraybackslash}p{0.46in}*{2}{>{\centering\arraybackslash}p{0.41in}}@{\hspace{10pt}}>{\centering\arraybackslash}p{0.83in}>{\centering\arraybackslash}p{0.43in}>{\centering\arraybackslash}p{0.37in}@{}}
    \toprule
    & \multicolumn{5}{c@{\hspace{10pt}}}{\textit{Partial scaling analysis}} & \multicolumn{3}{c@{}}{\textit{Full scaling analysis}} \\
    \cmidrule(l{2pt}r{12pt}){2-6} \cmidrule(l{2pt}){7-9}
    Criterion & Chinchilla & SL$^2$ & Jha et al. & PLES & NCPL & RS + Power Law & CARBS & \textbf{Ours} \\
    \midrule
    Extrapolation: Loss & \cmark & \cmark & \cmark & \textcolor{red!75!black}{\xmark} & \cmark & \cmark & \cmark & \cmark \\
    Extrapolation: Model size vs.\ data size (coarse) & \cmark & \textcolor{red!75!black}{\xmark} & (\cmark) & \textcolor{red!75!black}{\xmark} & \textcolor{red!75!black}{\xmark} & \cmark & \cmark & \cmark \\
    Extrapolation: Individual hyperparameters & \textcolor{red!75!black}{\xmark} & (\cmark) & \textcolor{red!75!black}{\xmark} & \cmark & \cmark & \cmark & \cmark & \cmark \\
    Extrapolation: Complete configuration (full) & \textcolor{red!75!black}{\xmark} & \textcolor{red!75!black}{\xmark} & \textcolor{red!75!black}{\xmark} & \textcolor{red!75!black}{\xmark} & \textcolor{red!75!black}{\xmark} & \cmark & \cmark & \cmark \\
    \midrule
    D1: Covers all scale parameters and hyperparameters & \textcolor{red!75!black}{\xmark} & (\cmark) & (\cmark) & (\cmark) & \cmark & \cmark & \cmark & \cmark \\
    D2: Joint scale--hyperparameter extrapolation model & \textcolor{red!75!black}{\xmark} & \cmark & \textcolor{red!75!black}{\xmark} & \textcolor{red!75!black}{\xmark} & \cmark & \textcolor{red!75!black}{\xmark} & \textcolor{red!75!black}{\xmark} & \cmark \\
    D2: Joint scale--hyperparameter acquisition model & \textcolor{red!75!black}{\xmark} & \cmark & \cmark & \cmark & \textcolor{red!75!black}{\xmark} & \textcolor{red!75!black}{\xmark} & \cmark & \cmark \\
    D3: Acquires runs without a fixed grid or pool & \textcolor{red!75!black}{\xmark} & \textcolor{red!75!black}{\xmark} & \textcolor{red!75!black}{\xmark} & \cmark & \textcolor{red!75!black}{\xmark} & \cmark & \cmark & \cmark \\
    D3: Acquisition accounts for the target scale & \textcolor{red!75!black}{\xmark} & \cmark & \textcolor{red!75!black}{\xmark} & (\cmark) & \textcolor{red!75!black}{\xmark} & \textcolor{red!75!black}{\xmark} & \textcolor{red!75!black}{\xmark} & \cmark \\
    \midrule
    D4: Consistently outperforms RS at $C_T$ & -- & -- & -- & -- & -- & -- & \textcolor{red!75!black}{\xmark} & \cmark \\
    \bottomrule
  \end{tabular}
\end{table*}

Scaling laws, the most established result of scaling analysis, leave most of these decisions open. They predict the loss at larger scales~\cite{kaplan-arxiv20a}, and the prescriptions derived from them tell how to split the target compute between model size and data size~\cite{hoffmann-neurips22a}. Following \citet{sermaxhaj-neurips26a}, we refer to these two settings as \emph{loss extrapolation} and \emph{coarse extrapolation}. Neither covers how to reach a given model size, which for a large language model (LLM) depends, e.g., on its embedding size, number of layers, and number of heads. Moreover, both typically assume that all remaining hyperparameters are already chosen optimally~\cite{zhang2026configurationtoperformancescalinglawneural}.

What practitioners need instead is \emph{full extrapolation}: predicting all scale parameters and all hyperparameters at the target scale. It subsumes the other two settings, as the complete configuration fixes the split between model and data, and with it the loss to expect. Therefore, it is surprising that this setting, which we refer to as \emph{full scaling analysis}, has received so little attention~\cite{sermaxhaj-neurips26a}.

To the best of our knowledge, full scaling analysis is not yet solved by any existing algorithm. Most approaches target loss or coarse extrapolation, or one or two hyperparameters, such as the learning rate and batch size~\cite{li-arxiv25a,chen2026ples}. Apart from simple baselines, such as random search (\emph{RS}) with power law fits, only \emph{CARBS}~\cite{fetterman-arxiv23a} extrapolates the complete configuration. However, in a controlled comparison, \citet[Table~4]{sermaxhaj-neurips26a} find that \emph{CARBS} does not consistently outperform \emph{RS}. Moreover, it remains open how such algorithms perform for further families of foundation models: Most scaling studies focus on LLMs~\cite{sengupta-arxiv25a}, and surrogate benchmarks for scaling analysis so far only exist for LLMs and vision-language models (VLMs)~\cite{sermaxhaj-neurips26a}.

{\clubpenalty=10000 %
Full scaling analysis poses three challenges, which no existing algorithm addresses together. Firstly, scale parameters and hyperparameters interact, and their optimum shifts with scale, so they have to be modeled jointly. Secondly, the target scale lies far beyond all observed runs ($20\times$ the compute in our experiments), so predictions have to hold up outside the observed range of compute. Thirdly, the search budget, i.e., the total compute of all observed runs, is limited, so it should be spent on the runs that reveal the most about the optimum at the target scale.\par}

\begin{figure*}[t]
  \centering
  \includegraphics[width=\textwidth]{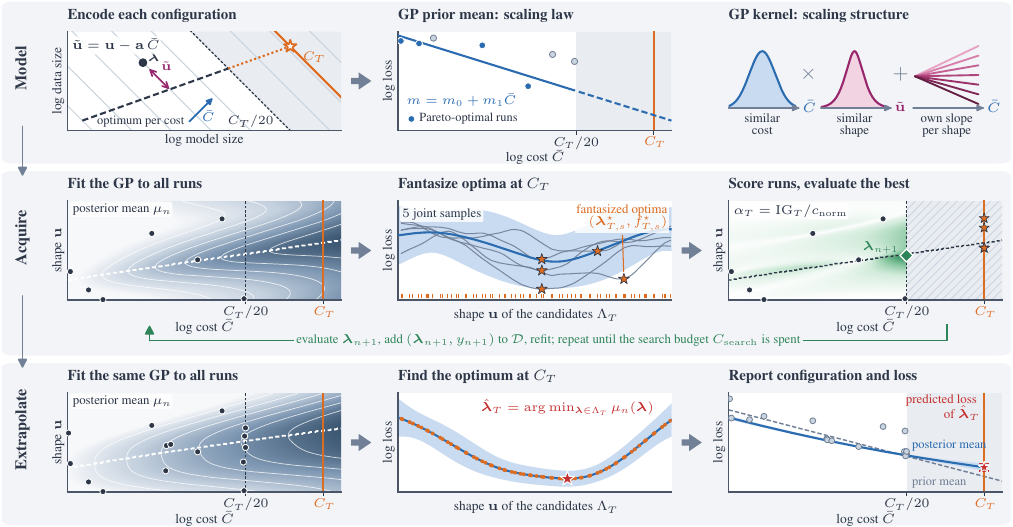}
  \caption{\textbf{ScAn-BO selects its runs and predicts the complete configuration at an unseen target scale with the same probabilistic model.}
  No run may cost more than $C_T/20$, so the optimum at the target compute $C_T$ has to be extrapolated.
  \textbf{Model} (\cref{sec:scaling_modeling}): The prior mean of the \emph{GP} follows a scaling law, and its kernel learns how the optimal shape $\tilde{\mathbf{u}}$ of a configuration, i.e., how it spends its compute, shifts with scale.
  \textbf{Acquire} (\cref{sec:scaling_acquisition}): ScAn-BO evaluates the runs that reveal the most about the optimum at $C_T$ for their cost, instead of those that perform best themselves.
  \textbf{Extrapolate} (\cref{sec:scaling_extrapolation}): The same \emph{GP} then predicts all scale parameters and hyperparameters at $C_T$, together with their loss.
  Dashed lines mark the best predicted shape at each cost. All panels show a two-dimensional toy problem, except for the schematics at the top left and top right.}
  \label{fig:scanbo-overview}
\end{figure*}

Our \textbf{main contribution} is ScAn-BO, a Bayesian optimization algorithm that addresses all three challenges and is the first with strong performance for full scaling analysis across three families of foundation models: LLMs, VLMs, and tabular foundation models (TFMs). In detail, we contribute the following:
{\setlength{\leftmargini}{1em} %
\begin{itemize}
  \item \textbf{Full scaling analysis as an open problem:} We make the case that full scaling analysis, a setting only recently introduced by ScAn-Bench~\cite{sermaxhaj-neurips26a}, is what practitioners need, contrast it with hyperparameter optimization and scaling laws, derive desiderata for algorithms that solve it in practice, and show that no existing approach fulfills all of them (\cref{sec:general_scan}, \cref{tab:related_work}).
  \item \textbf{An algorithm tailored to full scaling analysis:} We introduce ScAn-BO, which combines a joint probabilistic model of scale parameters and hyperparameters, a prior that encodes how the loss and the optimal configuration change with compute, and an acquisition function that selects the runs that are most informative about the optimal configuration at the target scale (\cref{sec:method}, \cref{fig:scanbo-overview}).
  \item \textbf{First surrogate benchmark for scaling TFMs:} We introduce ScAn-Bench-TFM, which is based on 3,288 trained configurations that span seven orders of magnitude in compute, and extends ScAn-Bench by a third family of foundation models (\cref{sec:tfm_scan_bench}).
  \item \textbf{State of the art across three model families:} In a comprehensive evaluation on LLMs, VLMs, and TFMs, we extrapolate to $20\times$ the compute of the largest observed run. ScAn-BO sets the state of the art for full scaling analysis, achieving the best average rank at every total search budget, from a tenth to twice the compute of a single target run (\cref{sec:experiments}).
\end{itemize}}

\section{The Case for Full Scaling Analysis}
\label{sec:general_scan}
Full scaling analysis is the problem that practitioners face before a large training run, yet it has barely been studied. In this section, we make the case for it as a research problem of its own: We formalize it, and show what sets it apart from hyperparameter optimization and scaling laws (\cref{sec:problem}). We then derive four desiderata for algorithms that solve it (\cref{sec:desiderata}), and show which of them existing approaches leave open (\cref{sec:open_desiderata}).

\subsection{Problem Statement: Optimizing at Unseen Scales}
\label{sec:problem}
Full scaling analysis asks for the best configuration at a scale at which no run can be observed. A configuration $\boldsymbol{\lambda}=(\lambda_s,\lambda_h)\in\Lambda$ consists of \emph{scale parameters} $\lambda_s$ (e.g., width, depth, tokens) and \emph{hyperparameters} $\lambda_h$ (e.g., learning rate, weight decay). Let $L(\boldsymbol{\lambda})$ be its final validation loss, and $C(\boldsymbol{\lambda})$ its training cost in FLOPs, which depends only on $\lambda_s$. For a target compute $C_T$, the goal is to find
\begin{equation}
\boldsymbol{\lambda}^\star\in\argmin_{\boldsymbol{\lambda}\in\Lambda} L(\boldsymbol{\lambda})
\quad\text{s.t.}\quad C(\boldsymbol{\lambda})\le C_T .
\label{eq:full_scan}
\end{equation}
An algorithm can only observe the losses $y_i$ of far smaller runs, $\mathcal{D}=\{(\boldsymbol{\lambda}_i,y_i)\}_{i=1}^n$, with a per-run cap $C(\boldsymbol{\lambda}_i)\le C_{\max}=C_T/\kappa$, where $\kappa>1$ (we use $\kappa=20$), and a total search budget $\sum_i C(\boldsymbol{\lambda}_i)\le C_{\text{search}}$. It has two phases: \emph{acquisition}, which chooses the runs, and \emph{extrapolation}, which maps them to a configuration $\hat{\boldsymbol{\lambda}}_T$ with $C(\hat{\boldsymbol{\lambda}}_T)\le C_T$. We judge $\hat{\boldsymbol{\lambda}}_T$ by its relative regret at $C_T$ (Appendix~\ref{metrics:rel_regret}). This setting was only recently introduced by \citet{sermaxhaj-neurips26a}. In this work, we ask what it takes to solve it, and start with what sets it apart from related problems.

\paragraph{Beyond hyperparameter optimization.} Unlike in hyperparameter optimization (HPO), the returned configuration can never be evaluated in full scaling analysis. HPO algorithms can evaluate the configurations that they return, including multi-fidelity and learning-curve approaches, which use cheap runs to decide which ones to evaluate at the target fidelity~\cite{swersky2014freezethaw,kandasamy-icml17a,kadra-neurips23a,rakotoarison-icml24a}. Here, the per-run cap rules this out, regardless of the search budget. Returning the best observed run, as is common in HPO, would leave at least $95\%$ of $C_T$ unused, and its configuration cannot simply be scaled up, as the optimum itself shifts with scale. Hence, the solution has to be extrapolated. Moreover, multi-fidelity approaches fix the target fidelity in advance, whereas here the scale parameters are themselves part of the solution: only the target compute is given, not how to spend it.

\paragraph{Beyond scaling laws.} Full scaling analysis subsumes the two settings that scaling laws address. In terms of \cref{eq:full_scan}, loss extrapolation predicts only the value of the minimum, and coarse extrapolation only how the minimizer splits $C_T$ between model size and data size. Full scaling analysis asks for the minimizer itself, i.e., every scale parameter and hyperparameter.

\subsection{Desiderata for Algorithms}
\label{sec:desiderata}
An algorithm for full scaling analysis has to do more than return a complete configuration: the configuration has to be strong at $C_T$, although it is inferred from a limited budget of much smaller runs. From this problem and its three challenges (\cref{sec:introduction}), we derive four desiderata, and compare existing approaches along them in \cref{tab:related_work}.

\paragraph{Complete coverage (D1).} An algorithm should cover all hyperparameters and all scale parameters, i.e., not only model and data size, but also, e.g., width and depth. Every parameter that it leaves out has to be set by a heuristic at $C_T$, where it can no longer be tuned.

\paragraph{Joint modeling (D2).} An algorithm should model scale parameters and hyperparameters jointly, as they interact, and their optimum shifts with scale, e.g., the optimal learning rate depends on the width~\cite{yang-neurips21a}. A separate fit per parameter can capture the shift, but not the interactions. Joint modeling is needed both in extrapolation, so that the returned parameters fit together, and in acquisition, so that each run is chosen in light of all parameters.

\paragraph{Target-directed acquisition (D3).} An algorithm should spend its limited search budget on the runs that reveal the most about the optimum at $C_T$, which are not necessarily the best runs below the per-run cap. For this, it should be free to choose any run below the cap, instead of being restricted to a predefined grid or pool.

\paragraph{Reliable extrapolation (D4).} The returned configuration has to hold up far outside the observed range of compute, as no run at $C_T$ is available to correct a prediction. Whether it does is an empirical question, so we require that an algorithm consistently outperforms a simple baseline at $C_T$: \emph{RS} with a separate power law fit per parameter.

D1 to D3 concern the design of an algorithm, and D4 its performance. In \cref{sec:exp_ablation}, we examine how the acquisition and the extrapolation of ScAn-BO contribute to D4.

\subsection{Related Work and Open Desiderata}
\label{sec:open_desiderata}
Existing approaches solve important parts of full scaling analysis, but none of them fulfills all four desiderata (\cref{tab:related_work}). As most of them were designed for a different goal, we mark in parentheses which desiderata remain open from the perspective of full scaling analysis.

\paragraph{Loss and coarse extrapolation.} Scaling laws have made the loss predictable across scales
\citep{hestness-arxiv17a,kaplan-arxiv20a,hoffmann-neurips22a,muennighoff-jmlr25a,videau-arxiv26a,li-neurips25a}
and yield the compute-optimal model size and data size, and further work studies how to choose and fit the runs behind them
\citep{porian-neurips24a,li-iclr25a,choshen-hitchhiker}. They are formulated in model size and data size, while all other scale parameters and the
hyperparameters are set by established heuristics \citep[Section~2]{hoffmann-neurips22a} (D1).

\paragraph{Further scale parameters and hyperparameters.} Further laws cover width and depth \citep{alabdulmohsin-neurips23a,mcleish-neurips25a},
learning rate and batch size \citep{li-arxiv25a,bjorck-iclr25a}, and weight decay and batch size
\citep{bergsma-neurips25a}, each for only a few parameters at a time (D2). Parameterizations transfer tuned hyperparameters
across width, depth, batch size and duration
\citep{yang-neurips21a,everett2024scaling,dey-neurips25a,mlodozeniec-iclr26a}. They are complementary to full scaling analysis, as
they take the target scale parameters as given (D1): even combined with Chinchilla, e.g., width vs.\ depth remains open.

\paragraph{Acquiring runs for scaling laws.} Recent work shows that selecting the runs substantially reduces the cost of scaling laws
\citep{li2026spendless,chen2026ples,jha2026amortizing,schram-arxiv26a}. SL$^2$ \citep{li2026spendless} selects those runs from a given pool (D3) that
make the predicted loss in a target region most accurate. PLES \citep{chen2026ples} and \citet{jha2026amortizing} use
BO with a joint model to estimate hyperparameter laws and the best-loss frontier, respectively. As their goal is an individual law,
their extrapolation does not model scale parameters and hyperparameters jointly (D2). Learned predictors map configurations
\citep{zhang2026configurationtoperformancescalinglawneural} or partial learning curves \citep{hu2026neural} to performance. They
learn from existing runs, so acquisition is outside their scope (D3).
Concurrent work on recommendation models \citep{landy-arxiv26a} uses BO to scale three architecture axes, sets the learning rate and batch size with a fitted schedule, and confirms the selected models in full training runs.

\paragraph{Full scaling analysis.} The work closest to ours is \emph{CARBS} \citep{fetterman-arxiv23a}, which showed that all parameters can be tuned while
scaling up, with a single search that yields a scaling trend for each of them. The search is guided by a joint model and follows the cost--loss Pareto front
instead of a given target scale (D3), and the trends are fitted separately per parameter (D2). When applied to full extrapolation, for which it was not originally
evaluated, \emph{CARBS} does not consistently outperform \emph{RS} \citep[Table~4]{sermaxhaj-neurips26a} (D4).

\section{ScAn-BO: Predicting Scale and Hyperparameters at Unseen Compute}
\label{sec:method}
ScAn-BO predicts the complete configuration $\boldsymbol{\lambda}=(\lambda_s,\lambda_h)$, i.e., all scale parameters and hyperparameters, at a target compute $C_T$ far beyond any observed run. To the best of our knowledge, it is the first algorithm that selects its runs to find this configuration and predicts it with the same probabilistic model.

Full scaling analysis breaks three assumptions of standard Bayesian optimization (BO) \citep{snoek2012practical}: The optimum can never be evaluated, as every run stays far below $C_T$. It lies far outside the data, where a Gaussian process (\emph{GP}) with a stationary kernel and a constant mean falls back to its prior. Finally, it shifts, as each level of compute has its own optimal configuration.

ScAn-BO therefore builds scaling into every step of BO (\cref{fig:scanbo-overview}). \textbf{Model:} The prior of its \emph{GP} follows the scaling law of the best achievable loss \citep{kaplan-arxiv20a}, and its kernel learns how the optimal configuration shifts with compute (\cref{sec:scaling_modeling}). \textbf{Acquisition:} It selects the runs that reveal the most about the optimum at $C_T$ per unit of log cost, instead of the runs that perform best themselves (\cref{sec:scaling_acquisition}). \textbf{Extrapolation:} The same posterior then predicts the complete configuration at $C_T$, without fitting a separate scaling law per parameter (\cref{sec:scaling_extrapolation}).

\subsection{A Joint Model That Tracks the Shifting Optimum}
\label{sec:scaling_modeling}
The model of ScAn-BO has to predict where no run exists, so what it assumes about scaling matters more than in standard BO. We model the log loss $f(\boldsymbol{\lambda})=\log L(\boldsymbol{\lambda})$ of all scale parameters and hyperparameters with a single \emph{GP} (D1, D2), and build scaling into both its prior mean and its kernel. The observed losses $y_i$ enter on the same log scale.

\paragraph{A prior mean that follows the compute-optimal frontier.}
The prior mean of ScAn-BO is a scaling law, as the prior has the most influence exactly where we have to predict. Where the covariance with all observations vanishes, the posterior mean falls back to the prior mean, so a constant prior mean, a common choice in BO \citep{de2020mean}, would ignore at $C_T$ that the loss falls with compute. We instead build in the best-understood regularity of foundation model training, the compute-optimal frontier: the lowest loss reachable with compute $C$ follows a power law, $L^\star(C) \approx A\,C^{-\alpha}$ \citep{kaplan-arxiv20a,hoffmann-neurips22a}, which is a line in log--log space. Writing $\bar C(\boldsymbol{\lambda})\in[0,1]$ for the log cost normalized over the search space, we take this line as the prior mean,
\begin{align}
  m(\boldsymbol{\lambda}) = m_0 + m_1\,\bar C(\boldsymbol{\lambda}). \label{eq:mean}
\end{align}
The coefficients $(m_0, m_1)$ are fitted by least squares to the Pareto-optimal
observations (the lowest loss observed per cost), refitted after every new
observation, and held fixed while the kernel is learned. The prior mean of a configuration is therefore the best loss that its cost allows, and the \emph{GP} models the deviation from this frontier. At
$C_T$, where no run exists, the prior over the optimal loss is centered on the
scaling-law extrapolation rather than on the average of the observed losses.

\paragraph{A kernel that learns how the optimum shifts.}
The kernel of ScAn-BO transfers the location of the optimum across compute, instead of assuming that it stays in place. This is crucial, as the kernel determines which runs inform which, and here it has to relate cheap runs to the target compute, although the optimum shifts in between. Parameterizations such as $\mu$P remove this shift along width by design \citep{yang-neurips21a}, but how much transfers depends on the parameterization and optimizer \citep{everett2024scaling}. We therefore learn the shift from the runs.

Runs at different costs cannot be compared parameter by parameter, because changing $\boldsymbol{\lambda}$ changes both how much compute a run uses and how that compute is spent. We therefore describe a configuration by two complementary coordinates: its normalized log cost $\bar C$, and its \emph{shape} $\mathbf{u}$, the projection of $\boldsymbol{\lambda}$ onto the directions along which the cost stays approximately constant (orthogonal to the least-squares direction of $\log C$). The shape covers everything that can change at a fixed cost: the split of compute between model size and data size, the aspect ratio of the model, and the hyperparameters. To follow the optimum, we measure the shape relative to a learned linear drift, $\tilde{\mathbf{u}} = \mathbf{u} - \mathbf{a}\,\bar C$, so that ``the same shape'' at two costs means the same position relative to the moving optimum. The kernel combines these coordinates as
\begin{align}
  k(\boldsymbol{\lambda},\boldsymbol{\lambda}') &= k_C(\bar C,\bar C')\,
      k_u(\tilde{\mathbf{u}},\tilde{\mathbf{u}}') \nonumber\\
  &\quad + \bar C\,\bar C'\,\big(v_1 + v_2\,
      \tilde{\mathbf{u}}^\top\tilde{\mathbf{u}}'\big). \label{eq:kernel}
\end{align}
The first term is a product of a squared-exponential kernel on cost and an ARD Mat\'ern-5/2 kernel on the drift-corrected shape, so two runs covary strongly only when they are close in both. With a long length scale on $\bar C$, the landscape learned at small budgets carries over to larger ones, and, through the drift, what carries over is the location of the optimum rather than a fixed configuration.

The second term is a Bayesian linear regression whose weights are scaled by
cost. It corresponds to adding $w_1\bar C + \bar C\,\mathbf{w}_2^\top
\tilde{\mathbf{u}}$ to $f$, with $w_1 \sim \mathcal{N}(0,v_1)$ and
$\mathbf{w}_2 \sim \mathcal{N}(\mathbf{0},v_2\mathbf{I})$
\citep[Section~2.7]{rasmussen2006gpml}: $w_1$ is a random correction to the slope
$m_1$ of the frontier, and $\mathbf{w}_2$ a trend in shape whose strength grows
with cost. \emph{CARBS} likewise found a linear kernel component crucial
for extrapolation \citep{fetterman-arxiv23a}.
Unlike a stationary kernel, these terms do not decay with distance,
so the model can correct the prior mean even far from the data, which is where the target compute lies.

\subsection{Target-Directed Acquisition by Information Gain}
\label{sec:scaling_acquisition}

ScAn-BO spends its search budget on what matters at the target scale (D3): Its acquisition function selects the configurations that are most informative about the optimum at the target compute $C_T$, instead of those that perform best at the scales it can observe. We represent $C_T$ by a finite set $\Lambda_T$ of
quasi-random candidates whose cost lies approximately at $C_T$, and denote the optimum among them by
$\boldsymbol{\lambda}^\star_T=\operatorname*{arg\,min}_{\boldsymbol{\lambda}\in\Lambda_T}f(\boldsymbol{\lambda})$
and $f^\star_T=f(\boldsymbol{\lambda}^\star_T)$. On $\Lambda_T$, the posterior of
$f$ is a multivariate Gaussian, from which we draw $S$ exact joint samples; their
minimizers and minima $(\boldsymbol{\lambda}^\star_{T,s},f^\star_{T,s})$ are
samples of $(\boldsymbol{\lambda}^\star_T,f^\star_T)$, which we call fantasized
optima. With
$\mathcal{D}^\star_T=\mathcal{D}\cup\{(\boldsymbol{\lambda}^\star_T,f^\star_T)\}$,
the information gain of an observation $y_{\boldsymbol{\lambda}}$ about the
optimum at $C_T$ is
\begin{equation}
\begin{split}
  \mathrm{IG}_T(\boldsymbol{\lambda}) &= H\bigl[p(y_{\boldsymbol{\lambda}}\mid\mathcal{D})\bigr]\\
  &\quad - \mathbb{E}_{\boldsymbol{\lambda}^\star_T\!,f^\star_T}\Bigl[
     H\bigl[p\bigl(y_{\boldsymbol{\lambda}}\mid\mathcal{D}^\star_T,\,
     f(\boldsymbol{\lambda})\ge f^\star_T\bigr)\bigr]\Bigr],
\end{split}
\label{eq:ig}
\end{equation}
the minimization form of Joint Entropy Search
(JES)~\citep{hvarfner2023jes,tu2022jesmo}, which combines the input-space entropy
of ES/PES~\citep{hennig2011es,hernandezlobato2014pes} with the output-space
entropy of MES~\citep{wang2018mes}, here with the optimum restricted to the target
compute. The bound $f(\boldsymbol{\lambda})\ge f^\star_T$ is approximate, as $\Lambda_T$ is finite (Appendix~\ref{app:acq}). Conditioning on the value of a fantasized optimum is exact via a rank-one update; the
entropy of the resulting truncated predictive distribution is estimated by
importance-weighted Monte Carlo, and the expectation by an average over the $S$
samples.

Since runs differ in cost by orders of magnitude, we select the next
configuration by cost-weighted information gain,
$\alpha_T(\boldsymbol{\lambda})=\mathrm{IG}_T(\boldsymbol{\lambda})/c_{\mathrm{norm}}(\boldsymbol{\lambda})$,
as in multi-task BO and FABOLAS~\citep{swersky2013mtbo,klein2017fabolas}. Unlike
these methods, we measure cost on a logarithmic scale: $c_{\mathrm{norm}}$ grows
linearly in $\log C$ (Appendix~\ref{app:acq}). This sublinear penalty plays the
role of cost-cooling~\citep{lee2020carbo} and of the cost exponent in
PLES~\citep{chen2026ples}: it favors cheap runs without excluding informative
larger ones.

\subsection{Extrapolating the Optimum to the Target Scale}
\label{sec:scaling_extrapolation}
After the search, ScAn-BO predicts the complete configuration at the target compute $C_T$ with the same model that selected the runs. Unlike in \emph{CARBS} \citep{fetterman-arxiv23a}, no separate regression is fitted per parameter, so the interactions between the parameters are taken into account (D2). Based on the posterior mean of the \emph{GP} fitted to all observations, we recommend
\begin{equation}
  \hat{\boldsymbol{\lambda}}_T
  = \operatorname*{arg\,min}_{\boldsymbol{\lambda}\in\Lambda_T}
    \mu_n(\boldsymbol{\lambda}),
  \label{eq:recommend}
\end{equation}
the configuration with the lowest expected log loss among the candidates at the
target compute. No runs exist at $C_T$, so the recommendation is taken over
the whole candidate set rather than only among evaluated configurations, which
\citet[Section~6.1]{garnett2023bayesian} calls the global reward. Because the prior mean follows the compute-optimal frontier and the linear terms of the kernel do not revert far from the data (Section~\ref{sec:scaling_modeling}), $\mu_n$
extrapolates along the scaling law, corrected by what the cheaper runs have
revealed about the landscape. The predicted loss of the recommendation is
$\exp\mu_n(\hat{\boldsymbol{\lambda}}_T)$, the median of its log-normal
predictive distribution, with a credible interval from the posterior variance
$k_n(\hat{\boldsymbol{\lambda}}_T,\hat{\boldsymbol{\lambda}}_T)$.

\section{ScAn-Bench-TFM: A Surrogate Benchmark for Scaling Tabular Foundation Models}
\label{sec:tfm_scan_bench}
We introduce ScAn-Bench-TFM, the first surrogate benchmark for scaling tabular foundation models (TFMs). It extends ScAn-Bench~\cite{sermaxhaj-neurips26a} beyond LLMs and VLMs to a model family for which deciding how to scale is particularly challenging: Many TFMs, such as TabPFN~\cite{hollmann-nature25a}, are pre-trained only on synthetic datasets drawn from a prior, so training data is cheap to generate, and its shape is itself a design choice. Moreover, they attend across both the rows and the columns of a table, so compute depends on the shape of the datasets as well as on the size of the model. In line with this, \citet{hog-arxiv26a} find that compute-optimal scaling of TFMs requires scaling the synthetic datasets along with the model. Thus, TFMs are a natural testbed for full scaling analysis, as splitting compute between model size and data size is not enough. In the following, we show that ScAn-Bench-TFM makes controlled comparisons affordable, covers the widest range of compute in ScAn-Bench, and predicts unseen configurations accurately.

\paragraph{Controlled and reproducible comparisons.}
Surrogate benchmarks are established practice in meta-algorithmic fields, such as hyperparameter optimization~\citep{eggensperger-aaai15a,pfisterer-automl22a}, neural architecture search~\citep{zela-iclr22a,yan-neurips21a,sukthanker-neurips24a}, and their combination~\citep{bansal-neurips22a}. There, a model fitted to a large set of collected training runs predicts the outcome of new ones, which allows for controlled and reproducible comparisons of algorithms. \citet{sermaxhaj-neurips26a} brought this practice to scaling analysis with ScAn-Bench, whose methodology we follow. For TFMs, the need is just as clear. Training the 3,288 configurations of ScAn-Bench-TFM took 16,123 GPU-hours, on average 4.9 GPU-hours per configuration, and without a surrogate, a comparison as in \cref{sec:experiments} would require new training runs for every algorithm, budget, and seed. With the surrogate, evaluating a configuration takes 0.0025 CPU core-hours on 8 cores, which makes such comparisons possible for labs without large GPU clusters.

\begin{figure*}[!t]
  \centering
  \includegraphics[width=\linewidth]{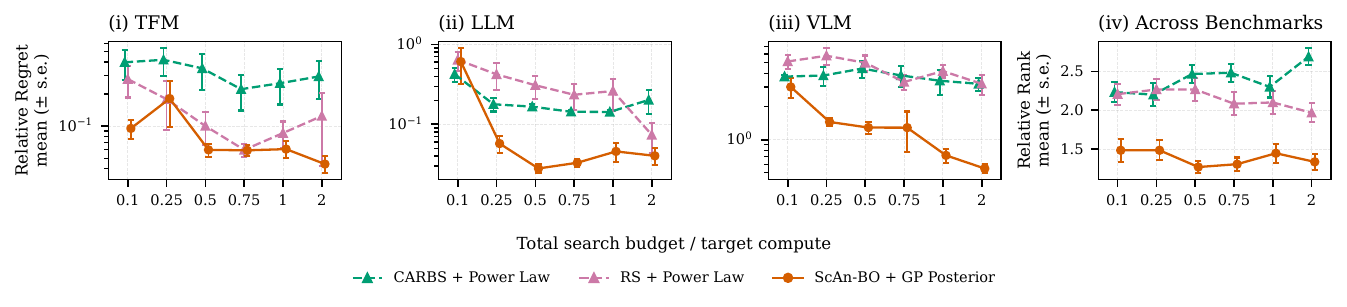}
  \caption{\textbf{Full scaling analysis with $20\times$ extrapolation.} (i--iii)~Relative regret $(L(\hat{\boldsymbol{\lambda}}_T)-L^\star)/L^\star$ of the configuration $\hat{\boldsymbol{\lambda}}_T$ that each method recommends at the target compute $C_T$, where $L^\star$ is the optimal loss of the surrogate at $C_T$ (lower is better, log scale), and (iv)~rank of the three methods averaged over the benchmarks (1 is best), as a function of the total search budget in units of $C_T$. No observed run may exceed $C_T/20$. Methods are named by their acquisition and extrapolation. Mean $\pm$ standard error over 10 seeds. ScAn-BO achieves the best average rank at every budget.}
  \label{fig:full-base}
\end{figure*}

\paragraph{Scale and hyperparameter space.}
ScAn-Bench-TFM is based on 3,288 trained configurations of nanoTabPFN~\cite{pfefferle-arxiv25a}, a compact open-source reimplementation of TabPFNv2. They span seven orders of magnitude in training compute, from $10^{10}$ to $10^{17}$ FLOPs, which is the widest range in ScAn-Bench (\cref{tab:tfm_space_scan}). TFMs are typically far smaller than LLMs: TabPFNv2, e.g., has $7$M parameters for classification and $11$M for regression~\cite{jäger2026tabpfn35technicalreport}, while our configurations reach up to $34$M. Each configuration consists of two hyperparameters (learning rate, effective batch size) and five scale parameters: the embedding size, the number of layers, the total number of training cells, and the maximum number of features and datapoints per synthetic dataset (\cref{tab:tfm_space_scan}). During training, we recorded the validation loss on held-out prior data at 30,664 checkpoints in total.

\paragraph{Accurate predictions for unseen configurations.}
The surrogate predicts the loss of unseen configurations accurately, with a Spearman rank correlation of $0.976$ and an RMSE of $0.082$ (\cref{tab:model_performance_main}). As in ScAn-Bench~\citep{sermaxhaj-neurips26a}, we compare TabPFN-3.5~\citep{jäger2026tabpfn35technicalreport}, AutoGluon, and three ensembles on held-out configurations, stratified by compute; we use 5-fold cross-validation (Appendix~\ref{app:tfm_surrogate}). TabPFN-3.5 is the most accurate on both metrics, so we use it as the surrogate in all experiments. It is distinct from the nanoTabPFN models under study.

\begin{table}[t]
\centering
\small
\caption{Surrogate performance on ScAn-Bench-TFM in predicting the validation loss on held-out prior data, measured by RMSE (lower is better) and Spearman rank correlation (higher is better). We report mean $\pm$ standard deviation over 5-fold cross-validation.}
\label{tab:model_performance_main}
\begin{tabular}{lcc}
\toprule
Surrogate & RMSE $\downarrow$ & Spearman $\rho$ $\uparrow$ \\
\midrule
TabPFN-3.5        & $\mathbf{0.082} \pm 0.003$ & $\mathbf{0.976} \pm 0.003$ \\
AutoGluon         & $0.096 \pm 0.003$          & $0.968 \pm 0.004$          \\
Ensemble XGBoost  & $0.136 \pm 0.002$          & $0.942 \pm 0.005$          \\
Ensemble Mix      & $0.162 \pm 0.001$          & $0.936 \pm 0.005$          \\
Ensemble LightGBM & $0.167 \pm 0.001$          & $0.936 \pm 0.005$          \\
\bottomrule
\end{tabular}
\end{table}

\section{Experiments}
\label{sec:experiments}
We show that ScAn-BO sets the state of the art for full scaling analysis on LLMs, VLMs, and TFMs, while extrapolating to $20\times$ the compute of the largest observed run. We first describe the setup (\cref{sec:exp_setup}), then compare ScAn-BO to the baselines (\cref{sec:exp_scan_bench}), and finally examine how its acquisition, its extrapolation, and the components of its \emph{GP} contribute to these results (\cref{sec:exp_ablation}).

\subsection{Setup: Extrapolation to \texorpdfstring{$20\times$}{20x} the Largest Run}
\label{sec:exp_setup}
Our setup mirrors the situation of practitioners: The complete configuration has to be predicted for a run with $20\times$ the compute of the largest run that can be observed. We vary only the total search budget, which shows how much compute an algorithm needs for a strong prediction.

\paragraph{Benchmarks.}
Our evaluation covers three families of foundation models, with the surrogate benchmarks ScAn-Bench-LLM and ScAn-Bench-VLM~\cite{sermaxhaj-neurips26a}, and our new ScAn-Bench-TFM (\cref{sec:tfm_scan_bench}). \cref{tab:benchmarks} summarizes their search spaces and scales. On ScAn-Bench-TFM, we search over three of its five scale parameters: the embedding size, the number of layers, and the total number of training cells.

\begin{table}[t]
  \caption{Surrogate benchmarks in our experiments, with the numbers of
hyperparameters and scale parameters that we search over and the target compute $C_T$ to which
all methods extrapolate.}
  \label{tab:benchmarks}
  \centering
  \fontsize{8}{9.6}\selectfont
  \setlength{\tabcolsep}{4pt}
      \begin{tabular}{@{}cccc@{}}
    \toprule
    Benchmark & \#Hyperparam. & \#Scale param. & $C_T$ (FLOPs) \\
    \midrule
    ScAn-Bench-LLM & 5 & 4 & $2.0\times10^{20}$ \\
    ScAn-Bench-VLM & 6 & 3 & $4.0\times10^{17}$ \\
    ScAn-Bench-TFM & 2 & 3 & $5.6\times10^{15}$ \\
    \bottomrule
\end{tabular}
\end{table}

\begin{figure*}[!t]
  \centering
  \begin{subfigure}{\textwidth}
    \centering
    \includegraphics[width=\linewidth]{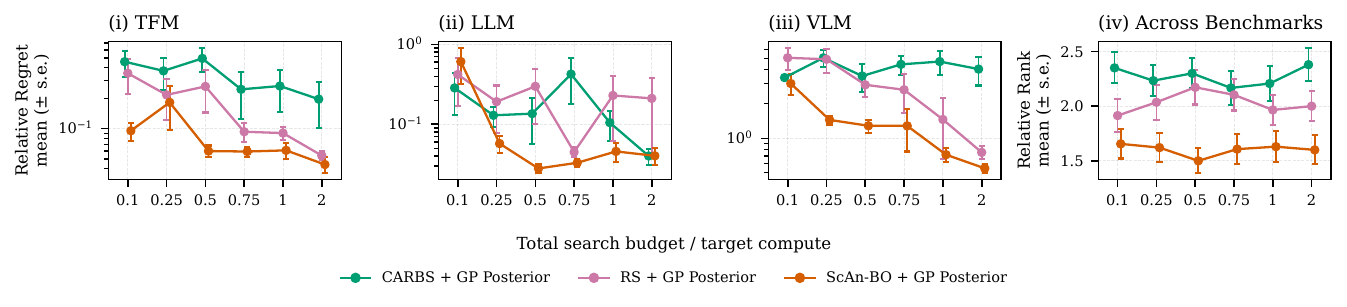}
    \caption{\textbf{Acquisition.} The runs of three acquisition strategies (ScAn-BO, \emph{CARBS}, and \emph{RS}), all extrapolated with the \emph{GP} posterior of ScAn-BO.}
    \label{fig:full-ab-da}
  \end{subfigure}

  \vspace{0.5em}

  \begin{subfigure}{\textwidth}
    \centering
    \includegraphics[width=\linewidth]{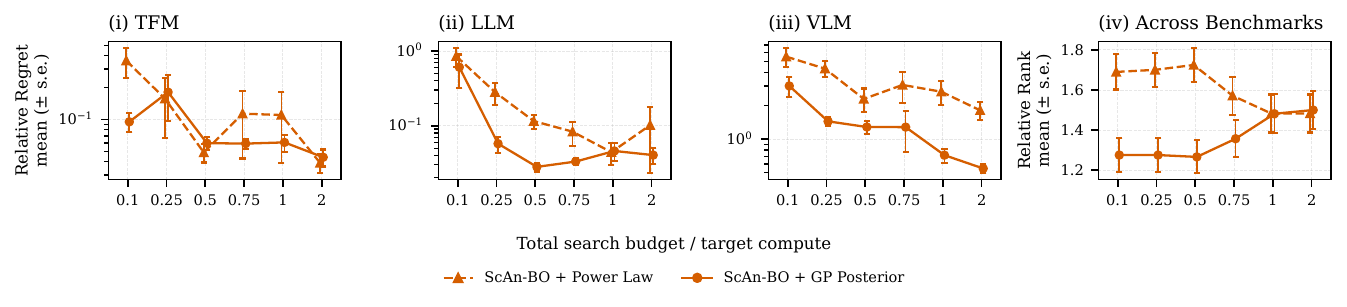}
    \caption{\textbf{Extrapolation.} The runs of ScAn-BO, extrapolated either with its \emph{GP} posterior or with the per-parameter power laws of the baselines.}
    \label{fig:full-ab-ex}
  \end{subfigure}

  \vspace{0.5em}

  \begin{subfigure}{\textwidth}
    \centering
    \includegraphics[width=\linewidth]{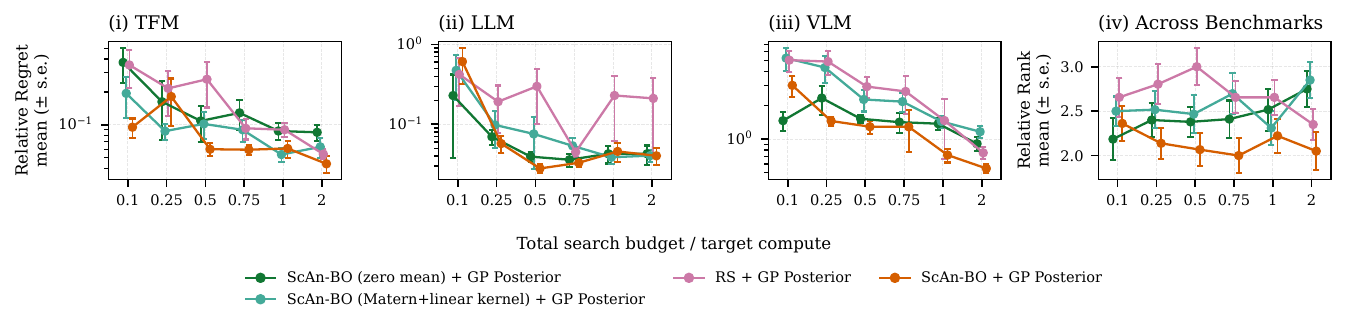}
    \caption{\textbf{\emph{GP} components.} ScAn-BO with a zero prior mean instead of the power-law mean, or with the Mat\'ern plus linear kernel of \emph{CARBS} instead of its own kernel, all extrapolated with the \emph{GP} posterior. \emph{RS} with the \emph{GP} posterior serves as a reference.}
    \label{fig:full-ab-gp}
  \end{subfigure}
  \caption{\textbf{Ablations of ScAn-BO with $20\times$ extrapolation.} Each row shows the relative regret at $C_T$ per benchmark and the rank averaged over the benchmarks, against the total search budget in units of $C_T$, in the setting of \cref{fig:full-base}. Ranks are among the methods of the same row, so they are not comparable across rows. Mean $\pm$ standard error over 10 seeds.}
  \label{fig:ablation}
\end{figure*}

\paragraph{Baselines.}
We compare to \emph{CARBS} and \emph{RS + Power Law}, the two baselines that ScAn-Bench~\cite{sermaxhaj-neurips26a} evaluates for full extrapolation. Few other algorithms apply to full scaling analysis: Most existing approaches extrapolate only the loss, model vs.\ data size, or one or two hyperparameters, or they learn from large collections of existing runs instead of acquiring runs (\cref{sec:general_scan}, \cref{tab:related_work}). Each baseline combines an acquisition strategy, which selects the runs, with an extrapolation method, which maps the observed runs to a configuration at $C_T$. \emph{CARBS}~\cite{fetterman-arxiv23a} obtains scaling trends for all parameters from one search. For acquisition, it searches locally around the cost--loss Pareto front, and for extrapolation, it fits each parameter of the Pareto-optimal runs separately as a function of compute~\cite{fetterman-arxiv23a}. \emph{RS + Power Law} combines random search for acquisition, which samples configurations uniformly below the per-run cap and is a strong baseline for hyperparameter optimization~\cite{bergstra-jmlr12a}, with the same per-parameter fit for extrapolation: a power law in compute for parameters searched on a log scale, and a linear fit otherwise. Thus, the two baselines differ only in acquisition. Our implementations build on those of ScAn-Bench, with the same \emph{CARBS} release and settings and one correction to \emph{CARBS} (see Appendix~\ref{app:baselines}). Together with a different target compute and a wider range of search budgets (\cref{tab:compute}), this means that our results are not directly comparable to those of ScAn-Bench.

\paragraph{Evaluation protocol.}
We follow ScAn-Bench~\cite{sermaxhaj-neurips26a} and distinguish between the extrapolation distance and the search budget. The \emph{extrapolation distance} is fixed to $20\times$: No observed run may use more than $1/20$ of the target compute $C_T$, so every algorithm has to extrapolate to $20\times$ the compute of the largest run it can observe. The search budget $C_{\text{search}}$ is the total compute, summed over all observed runs. We evaluate search budgets from $0.1\,C_T$ to $2\,C_T$; \cref{tab:compute} gives $C_T$, the per-run cap, and the search budgets of each benchmark. Thus, a larger search budget allows for more runs, but not for runs closer to the target scale.

\subsection{State of the Art on LLMs, VLMs, and TFMs}
\label{sec:exp_scan_bench}
ScAn-BO consistently outperforms both baselines, \emph{CARBS} and \emph{RS} with their per-parameter extrapolation (\cref{fig:full-base}): Across LLMs, VLMs, and TFMs, it achieves the best average rank at every search budget, and the lowest relative regret in 16 of the 18 combinations of benchmark and budget. The relative regret measures by how much the loss of the recommended configuration exceeds the optimal loss of the surrogate at $C_T$, relative to that optimum (Appendix~\ref{metrics:rel_regret}). On the LLM benchmark at $0.5\,C_T$, for example, i.e., half the cost of a single run at the target compute, its relative regret is $11\times$ and $5.9\times$ lower than those of \emph{RS} and \emph{CARBS}, respectively. On the VLM benchmark, ScAn-BO with a search budget of only $0.25\,C_T$ achieves less than half the relative regret of either baseline at any budget up to $2\,C_T$, i.e., with an $8\times$ smaller search budget.

ScAn-BO also benefits from additional budget: Its relative regret largely decreases as the budget grows, which shows that its runs are informative about the target. That of \emph{CARBS} decreases much less, so its gap to ScAn-BO widens with the budget, to at least $5\times$ at $2\,C_T$ on every benchmark. That of \emph{RS} decreases on the LLM benchmark, but not consistently on the other two, as its runs are not selected to inform the extrapolation.

These results are consistent with modeling scale parameters and hyperparameters jointly (D2), which the per-parameter fits of both baselines do not. \cref{sec:exp_ablation} separates the contributions of acquisition and extrapolation.

\subsection{Ablation Study}
\label{sec:exp_ablation}
Both phases of ScAn-BO, acquisition and extrapolation, contribute to its performance. As each method in \cref{sec:exp_scan_bench} couples the two, we ablate the two phases of ScAn-BO separately, and then the components of its \emph{GP}, changing one choice at a time (\cref{fig:ablation}).

\paragraph{Acquisition.}
The runs that ScAn-BO selects lead to the best average rank at every budget, even if all methods use the same extrapolation. \cref{fig:full-ab-da} extrapolates the runs of all three acquisition strategies in the same way, with the posterior mean of the \emph{GP} of ScAn-BO. With this extrapolation, the relative regret of \emph{RS} still decreases with the budget on the TFM and VLM benchmarks, while that of \emph{CARBS} does not decrease consistently. Thus, the runs of \emph{RS} become informative about the target once they are modeled jointly, whereas those of \emph{CARBS}, which by design concentrate around its Pareto front, add little information.

\paragraph{Extrapolation.}
Modeling the parameters jointly matters most when the budget is small. \cref{fig:full-ab-ex} extrapolates the runs of ScAn-BO either with its \emph{GP} posterior or with the per-parameter power laws of the baselines. The \emph{GP} posterior achieves a lower relative regret on the VLM benchmark at every budget and on the LLM benchmark at every budget but $1\,C_T$, while the results on the TFM benchmark are mixed. It also achieves the better average rank up to $0.75\,C_T$, and from $1\,C_T$ on, the two are on par.

\paragraph{\emph{GP} components.}
Both the prior mean and the kernel contribute to the performance of ScAn-BO, especially at larger budgets. \cref{fig:full-ab-gp} replaces one component of the \emph{GP} at a time with a standard choice: the power-law prior mean with a zero mean, or the scaling kernel with the Mat\'ern plus linear kernel of \emph{CARBS}~\cite{fetterman-arxiv23a}, which also contains a linear trend. \emph{RS} with the \emph{GP} posterior serves as a reference. The full \emph{GP} achieves the best average rank from $0.25\,C_T$ on. Only at $0.1\,C_T$ does the zero mean rank slightly better, owing to the LLM and VLM benchmarks. The gap is largest at $2\,C_T$, where both even rank below \emph{RS}.

\section{Conclusion}
\label{sec:conclusion}
We made the case for full scaling analysis: choosing all scale parameters and hyperparameters for a target compute at which tuning is out of reach. ScAn-BO approaches it with a single probabilistic model that encodes scaling laws in its prior, selects the runs most informative about the optimum at the target scale, and extrapolates the complete configuration from them. Extrapolating to $20\times$ the compute of the largest observed run, it achieves the best average rank at every search budget across LLMs, VLMs, and TFMs. This suggests that architecture and hyperparameters do not have to be fixed by heuristics before scaling up, but can be inferred jointly from small runs.

\paragraph{Limitations.}

Firstly, our experiments use surrogate benchmarks, and do not reach the scale of frontier models. Surrogates allow for controlled comparisons across many budgets, seeds, and model families, and are established practice in meta-algorithmic fields~\cite{eggensperger-aaai15a,pfisterer-automl22a,zela-iclr22a,yan-neurips21a,sermaxhaj-neurips26a}. Moreover, our target scales span more than four orders of magnitude, and ScAn-BO performs strongly at both ends, which suggests that its strengths are not tied to a particular scale. Secondly, we target the validation loss, which can favor a different configuration than downstream tasks~\cite{hog-arxiv26a}. However, this keeps our evaluation independent of the choice of downstream tasks, in line with ScAn-Bench~\cite{sermaxhaj-neurips26a}. We leave frontier scale and downstream tasks to future work.

\section*{AI Disclosure Statement}
We used generative AI tools to develop the conceptual framing, search for and compare related work, including \cref{tab:related_work}, draft parts of the manuscript, plan the experiments, and write parts of the experimental code. The authors reviewed and revised all AI-generated text, checked all claims, citations, and table entries against the original sources, chose the final experiments, reviewed and tested all generated code, and take full responsibility for the content of this paper.

\clearpage %
\section*{Acknowledgements}
\textbf{NA} is supported by the Konrad Zuse School of Excellence in Learning and Intelligent Systems (ELIZA) through the DAAD programme Konrad Zuse Schools of Excellence in Artificial Intelligence, sponsored by the Federal Ministry of Education and Research.
\textbf{JH} acknowledges funding by the German Research Foundation (DFG) under SFB 1597 (SmallData), grant no.~499552394.
\textbf{JJ} acknowledges (co-)funding by the European Union under grant nos.~101195233 (openEuroLLM) and 101198470 (LLMs4EU) from the Digital Europe Programme, 101214398 (ELLIOT) from Horizon Europe, and 101182737 (MINERVA) from the EuroHPC Joint Undertaking, and by the German Federal Ministry of Research, Technology and Space (BMFTR) under grant nos.~01IS24085C (OPENHAFM) and 16HPC117K (MINERVA).
\textbf{FH} acknowledges the financial support of the Hector Foundation.

This research was funded by the DFG under grant no.~539134284, through EFRE (FEIH\_2698644) and the state of Baden-W\"urttemberg, and by the European Union via ERC Consolidator Grant DeepLearning 2.0, grant no.~101045765. Views and opinions expressed are however those of the author(s) only and do not necessarily reflect those of the European Union or the European Research Council. Neither the European Union nor the granting authority can be held responsible for them.

We gratefully acknowledge the computing time on the high-performance computer at the NHR Center of TU Dresden, jointly supported by the BMFTR and the state governments participating in the NHR (\url{www.nhr-verein.de/unsere-partner}).
This work is part of Project Nucleus, which the Gauss Centre for Supercomputing e.V. (GCS) supports with computing time on the supercomputer JUPITER at J\"ulich Supercomputing Centre (JSC).
ScAn-Bench~\cite{sermaxhaj-neurips26a}, which our evaluation builds on, was created in part with computing time provided by GCS through the John von Neumann Institute for Computing (NIC) on JUWELS~\cite{jsc-juwels21a} at JSC.

\begin{center}
  \includegraphics[width=0.38\linewidth]{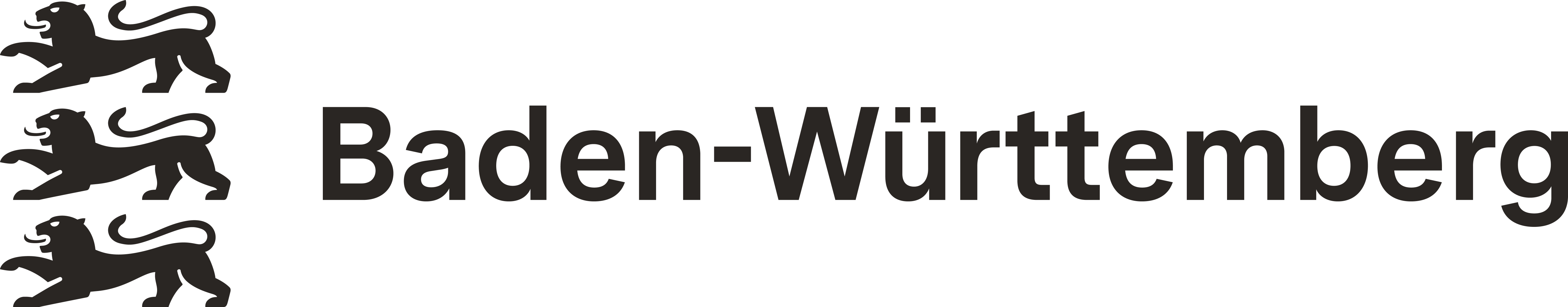}\hspace{0.08\linewidth}%
  \includegraphics[width=0.38\linewidth]{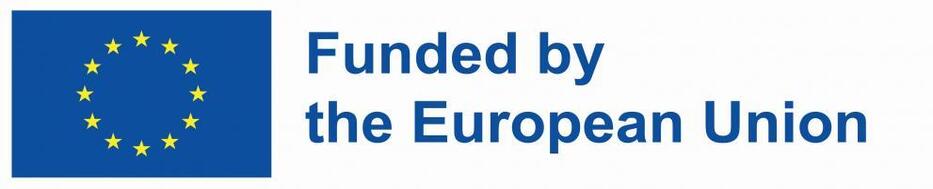}
\end{center}

\bibliography{references,strings,lib,proc}

\begin{thebibliography}{62}
\providecommand{\natexlab}[1]{#1}
\providecommand{\url}[1]{\texttt{#1}}
\expandafter\ifx\csname urlstyle\endcsname\relax
  \providecommand{\doi}[1]{doi: #1}\else
  \providecommand{\doi}{doi: \begingroup \urlstyle{rm}\Url}\fi

\bibitem[Alabdulmohsin et~al.(2023)Alabdulmohsin, Zhai, Kolesnikov, and
  Beyer]{alabdulmohsin-neurips23a}
Alabdulmohsin, I., Zhai, X., Kolesnikov, A., and Beyer, L.
\newblock {G}etting {V}it in {S}hape: {S}caling laws for compute-optimal model
  design.
\newblock In  \citet{neurips23}.

\bibitem[Bansal et~al.(2022)Bansal, Stoll, Janowski, Zela, and
  Hutter]{bansal-neurips22a}
Bansal, A., Stoll, D., Janowski, M., Zela, A., and Hutter, F.
\newblock {JAHS}-bench-201: A foundation for research on joint architecture and
  hyperparameter search.
\newblock In \emph{Proceedings of the 35th International Conference on Advances
  in Neural Information Processing Systems ({N}eur{IPS}'22)}, 2022.

\bibitem[Bergsma et~al.(2025)Bergsma, Dey, Gosal, Gray, Soboleva, and
  Hestness]{bergsma-neurips25a}
Bergsma, S., Dey, N., Gosal, G., Gray, G., Soboleva, D., and Hestness, J.
\newblock Power lines: Scaling laws for weight decay and batch size in {LLM}
  pre-training.
\newblock In \emph{Advances in Neural Information Processing Systems},
  volume~38, 2025.

\bibitem[Bergstra \& Bengio(2012)Bergstra and Bengio]{bergstra-jmlr12a}
Bergstra, J. and Bengio, Y.
\newblock Random search for hyper-parameter optimization.
\newblock \emph{Journal of Machine Learning Research}, 13:\penalty0 281--305,
  2012.

\bibitem[Bjorck et~al.(2025)Bjorck, Benhaim, Chaudhary, Wei, and
  Song]{bjorck-iclr25a}
Bjorck, J., Benhaim, A., Chaudhary, V., Wei, F., and Song, X.
\newblock Scaling optimal {LR} across token horizons.
\newblock In \emph{International Conference on Learning Representations}, 2025.

\bibitem[Chen \& Guestrin(2016)Chen and Guestrin]{chen-kdd16a}
Chen, T. and Guestrin, C.
\newblock {XGBoost}: {A} scalable tree boosting system.
\newblock In Krishnapuram, B., Shah, M., Smola, A., Aggarwal, C., Shen, D., and
  Rastogi, R. (eds.), \emph{Proceedings of the 22nd {ACM} {SIGKDD}
  International Conference on Knowledge Discovery and Data Mining ({KDD}'16)},
  pp.\  785--794. ACM Press, 2016.

\bibitem[Chen et~al.(2026)Chen, Ament, Eriksson, Balandat, Low, Bakshy, and
  Lin]{chen2026ples}
Chen, Z., Ament, S., Eriksson, D., Balandat, M., Low, B. K.~H., Bakshy, E., and
  Lin, J.~A.
\newblock Efficiently estimating optimal hyperparameter scaling laws through
  power-law entropy search, 2026.
\newblock URL \url{https://arxiv.org/abs/2609.01431}.

\bibitem[Choshen et~al.(2025)Choshen, Zhang, and Andreas]{choshen-hitchhiker}
Choshen, L., Zhang, Y., and Andreas, J.
\newblock A hitchhiker's guide to scaling law estimation.
\newblock In \emph{Proceedings of the 42nd International Conference on Machine
  Learning}, volume 267 of \emph{Proceedings of Machine Learning Research},
  pp.\  10683--10699. PMLR, 2025.

\bibitem[De~Ath et~al.(2020)De~Ath, Fieldsend, and Everson]{de2020mean}
De~Ath, G., Fieldsend, J.~E., and Everson, R.~M.
\newblock What do you mean? {T}he role of the mean function in {B}ayesian
  optimisation.
\newblock In \emph{Proceedings of the Genetic and Evolutionary Computation
  Conference Companion}, pp.\  1623--1631. ACM, 2020.
\newblock \doi{10.1145/3377929.3398118}.

\bibitem[Dey et~al.(2025)Dey, Zhang, Noci, Li, Bordelon, Bergsma, Pehlevan,
  Hanin, and Hestness]{dey-neurips25a}
Dey, N., Zhang, B.~C., Noci, L., Li, M., Bordelon, B., Bergsma, S., Pehlevan,
  C., Hanin, B., and Hestness, J.
\newblock Don't be lazy: {CompleteP} enables compute-efficient deep
  transformers.
\newblock In \emph{Advances in Neural Information Processing Systems},
  volume~38, 2025.

\bibitem[Eggensperger et~al.(2015)Eggensperger, Hutter, Hoos, and
  Leyton-Brown]{eggensperger-aaai15a}
Eggensperger, K., Hutter, F., Hoos, H., and Leyton-Brown, K.
\newblock Efficient benchmarking of hyperparameter optimizers via surrogates.
\newblock In Bonet, B. and Koenig, S. (eds.), \emph{Proceedings of the
  Twenty-ninth {AAAI} Conference on Artificial Intelligence ({AAAI}'15)}, pp.\
  1114--1120. {AAAI} Press, 2015.

\bibitem[Erickson et~al.(2020)Erickson, Mueller, Shirkov, Zhang, Larroy, Li,
  and Smola]{erickson-arxiv20a}
Erickson, N., Mueller, J., Shirkov, A., Zhang, H., Larroy, P., Li, M., and
  Smola, A.
\newblock Autogluon-tabular: Robust and accurate automl for structured data.
\newblock \emph{arXiv:2003.06505 [stat.ML]}, 2020.

\bibitem[Everett et~al.(2024)Everett, Xiao, Wortsman, Alemi, Novak, Liu, Gur,
  Sohl-Dickstein, Kaelbling, Lee, and Pennington]{everett2024scaling}
Everett, K., Xiao, L., Wortsman, M., Alemi, A.~A., Novak, R., Liu, P.~J., Gur,
  I., Sohl-Dickstein, J., Kaelbling, L.~P., Lee, J., and Pennington, J.
\newblock Scaling exponents across parameterizations and optimizers.
\newblock In \emph{Proceedings of the 41st International Conference on Machine
  Learning}, volume 235 of \emph{Proceedings of Machine Learning Research},
  pp.\  12666--12700. PMLR, 2024.

\bibitem[Fetterman et~al.(2023)Fetterman, Kitanidis, Albrecht, Polizzi,
  Fogelman, Knutins, Wróblewski, Simon, and Qiu]{fetterman-arxiv23a}
Fetterman, A.~J., Kitanidis, E., Albrecht, J., Polizzi, Z., Fogelman, B.,
  Knutins, M., Wróblewski, B., Simon, J.~B., and Qiu, K.
\newblock Tune as you scale: Hyperparameter optimization for compute efficient
  training, 2023.

\bibitem[Garnett(2023)]{garnett2023bayesian}
Garnett, R.
\newblock \emph{{Bayesian Optimization}}.
\newblock Cambridge University Press, 2023.

\bibitem[Globerson et~al.(2024)Globerson, Mackey, Belgrave, Fan, Paquet,
  Tomczak, and Zhang]{neurips24}
Globerson, A., Mackey, L., Belgrave, D., Fan, A., Paquet, U., Tomczak, J., and
  Zhang, C. (eds.).
\newblock \emph{Proceedings of the 37th International Conference on Advances in
  Neural Information Processing Systems ({N}eur{IPS}'24)}, 2024. Curran
  Associates.

\bibitem[Hennig \& Schuler(2012)Hennig and Schuler]{hennig2011es}
Hennig, P. and Schuler, C.~J.
\newblock Entropy search for information-efficient global optimization.
\newblock \emph{Journal of Machine Learning Research}, 13\penalty0
  (57):\penalty0 1809--1837, 2012.

\bibitem[Hern{\'a}ndez-Lobato et~al.(2014)Hern{\'a}ndez-Lobato, Hoffman, and
  Ghahramani]{hernandezlobato2014pes}
Hern{\'a}ndez-Lobato, J.~M., Hoffman, M.~W., and Ghahramani, Z.
\newblock Predictive entropy search for efficient global optimization of
  black-box functions.
\newblock In \emph{Advances in Neural Information Processing Systems},
  volume~27, pp.\  918--926, 2014.

\bibitem[Hestness et~al.(2017)Hestness, Narang, Ardalani, Diamos, Jun,
  Kianinejad, Patwary, Yang, and Zhou]{hestness-arxiv17a}
Hestness, J., Narang, S., Ardalani, N., Diamos, G., Jun, H., Kianinejad, H.,
  Patwary, M. M.~A., Yang, Y., and Zhou, Y.
\newblock Deep learning scaling is predictable, empirically, 2017.
\newblock URL \url{https://arxiv.org/abs/1712.00409}.

\bibitem[Hoffmann et~al.(2022)Hoffmann, Borgeaud, Mensch, Buchatskaya, Cai,
  Rutherford, de~Las~Casas, Hendricks, Welbl, Clark, Hennigan, Noland,
  Millican, van~den Driessche, Damoc, Guy, Osindero, Simonyan, Elsen, Rae,
  Vinyals, and Sifre]{hoffmann-neurips22a}
Hoffmann, J., Borgeaud, S., Mensch, A., Buchatskaya, E., Cai, T., Rutherford,
  E., de~Las~Casas, D., Hendricks, L.~A., Welbl, J., Clark, A., Hennigan, T.,
  Noland, E., Millican, K., van~den Driessche, G., Damoc, B., Guy, A.,
  Osindero, S., Simonyan, K., Elsen, E., Rae, J.~W., Vinyals, O., and Sifre, L.
\newblock Training compute-optimal large language models.
\newblock In \emph{Proceedings of the 35th International Conference on Advances
  in Neural Information Processing Systems ({N}eur{IPS}'22)}, 2022.

\bibitem[Hog et~al.(2026)Hog, Mallik, Adriaensen, Metzen, Viering, Stoll, and
  Hutter]{hog-arxiv26a}
Hog, J., Mallik, N., Adriaensen, S., Metzen, J.~H., Viering, T., Stoll, D., and
  Hutter, F.
\newblock Towards reliable scaling laws for tabular foundation models, 2026.
\newblock URL \url{https://arxiv.org/abs/2611.24214}.

\bibitem[Hollmann et~al.(2025)Hollmann, M{\"u}ller, Purucker, Krishnakumar,
  K{\"o}rfer, Hoo, Schirrmeister, and Hutter]{hollmann-nature25a}
Hollmann, N., M{\"u}ller, S., Purucker, L., Krishnakumar, A., K{\"o}rfer, M.,
  Hoo, S.~B., Schirrmeister, R.~T., and Hutter, F.
\newblock Accurate predictions on small data with a tabular foundation model.
\newblock \emph{Nature}, 637\penalty0 (8045):\penalty0 319--326, 2025.

\bibitem[Hu et~al.(2026)Hu, Pan, Jhaveri, Lourie, and Cho]{hu2026neural}
Hu, M.~Y., Pan, J., Jhaveri, A.~R., Lourie, N., and Cho, K.
\newblock Neural neural scaling laws, 2026.
\newblock URL \url{https://arxiv.org/abs/2601.19831}.

\bibitem[Hvarfner et~al.(2022)Hvarfner, Hutter, and Nardi]{hvarfner2023jes}
Hvarfner, C., Hutter, F., and Nardi, L.
\newblock Joint entropy search for maximally-informed {B}ayesian optimization.
\newblock In \emph{Advances in Neural Information Processing Systems},
  volume~35, pp.\  11494--11506, 2022.

\bibitem[Jha et~al.(2026)Jha, Onuţu, Mallik, Haldar, Laing, Ajroldi, Liu,
  Vanschoren, and Klein]{jha2026amortizing}
Jha, A.~K., Onuţu, D.~A., Mallik, N., Haldar, S., Laing, S., Ajroldi, N., Liu,
  S., Vanschoren, J., and Klein, A.
\newblock Amortizing scaling law construction costs, 2026.
\newblock URL \url{https://arxiv.org/abs/2609.05016}.

\bibitem[{J\"ulich Supercomputing Centre}(2021)]{jsc-juwels21a}
{J\"ulich Supercomputing Centre}.
\newblock {JUWELS} cluster and booster: Exascale pathfinder with modular
  supercomputing architecture at {J}uelich {S}upercomputing {C}entre.
\newblock \emph{Journal of large-scale research facilities}, 7\penalty0 (A183),
  2021.
\newblock \doi{10.17815/jlsrf-7-183}.

\bibitem[Jäger et~al.(2026)Jäger, Erickson, Grinsztajn, Birkel, Flöge, Key,
  Kaya, Kübler, Frankel, Schröder, Garg, Metzen, Salinas, Bing, Collins,
  Çelik, Balazadeh, Sidhoum, Pereda, Roof, Tschalzev, Guo, Singer, Purucker,
  Robertson, Salmon, Jund, Chen, Kriuchkova, Cahu, Kalfon, Hayler, Grab,
  Monteiro, Wehrhahn, Safaric, Cornu, Arazi, Grace, Alessi, Manium, Schölkopf,
  LeCun, Hulsebos, Gambhir, Hollmann, and
  Hutter]{jäger2026tabpfn35technicalreport}
Jäger, B., Erickson, N., Grinsztajn, L., Birkel, F., Flöge, K., Key, O.,
  Kaya, K., Kübler, J., Frankel, A., Schröder, T., Garg, A., Metzen, J.~H.,
  Salinas, D., Bing, S., Collins, K., Çelik, T., Balazadeh, V., Sidhoum, L.,
  Pereda, T., Roof, B., Tschalzev, A., Guo, S., Singer, P., Purucker, L.,
  Robertson, J., Salmon, M., Jund, P., Chen, J., Kriuchkova, D., Cahu, A.,
  Kalfon, E., Hayler, A., Grab, G., Monteiro, V., Wehrhahn, L., Safaric, D.,
  Cornu, C., Arazi, A., Grace, R., Alessi, S., Manium, M., Schölkopf, B.,
  LeCun, Y., Hulsebos, M., Gambhir, S., Hollmann, N., and Hutter, F.
\newblock {TabPFN-3.5}: Technical report, 2026.
\newblock URL \url{https://arxiv.org/abs/2609.17895}.

\bibitem[Kadra et~al.(2023)Kadra, Janowski, Wistuba, and
  Grabocka]{kadra-neurips23a}
Kadra, A., Janowski, M., Wistuba, M., and Grabocka, J.
\newblock Scaling laws for hyperparameter optimization.
\newblock In  \citet{neurips23}, pp.\  47527--47553.

\bibitem[Kandasamy et~al.(2017)Kandasamy, Dasarathy, Schneider, and
  P\'{o}czos]{kandasamy-icml17a}
Kandasamy, K., Dasarathy, G., Schneider, J., and P\'{o}czos, B.
\newblock Multi-fidelity {Bayesian} {Optimisation} with {Continuous}
  {Approximations}.
\newblock In Precup, D. and Teh, Y. (eds.), \emph{Proceedings of the 34th
  International Conference on Machine Learning ({ICML}'17)}, volume~70, pp.\
  1799--1808. Proceedings of Machine Learning Research, 2017.

\bibitem[Kaplan et~al.(2020)Kaplan, McCandlish, Henighan, Brown, Chess, Child,
  Gray, Radford, Wu, and Amodei]{kaplan-arxiv20a}
Kaplan, J., McCandlish, S., Henighan, T., Brown, T., Chess, B., Child, R.,
  Gray, S., Radford, A., Wu, J., and Amodei, D.
\newblock Scaling laws for neural language models.
\newblock \emph{arXiv:2001.08361 [cs.LG]}, 2020.

\bibitem[Ke et~al.(2017)Ke, Meng, Finley, Wang, Chen, Ma, Ye, and
  Liu]{ke-neurips17a}
Ke, G., Meng, Q., Finley, T., Wang, T., Chen, W., Ma, W., Ye, Q., and Liu,
  T.-Y.
\newblock Lightgbm: A highly efficient gradient boosting decision tree.
\newblock In \emph{Proceedings of the 31st International Conference on Advances
  in Neural Information Processing Systems ({N}eur{IPS}'17)}, 2017.

\bibitem[Klein et~al.(2017)Klein, Falkner, Bartels, Hennig, and
  Hutter]{klein2017fabolas}
Klein, A., Falkner, S., Bartels, S., Hennig, P., and Hutter, F.
\newblock Fast {B}ayesian optimization of machine learning hyperparameters on
  large datasets.
\newblock In \emph{Proceedings of the 20th International Conference on
  Artificial Intelligence and Statistics}, volume~54 of \emph{Proceedings of
  Machine Learning Research}, pp.\  528--536. PMLR, 2017.

\bibitem[Landy et~al.(2026)Landy, Tiao, Xuan, Hang, Khandpur, Vepa,
  Raghavendran, Agrawal, Liu, Liu, Yao, Vahdatpour, and
  Gligorijevic]{landy-arxiv26a}
Landy, J.~M., Tiao, L.~C., Xuan, Y., Hang, L.~K., Khandpur, R.~P., Vepa, A.~M.,
  Raghavendran, S., Agrawal, A., Liu, X.~L., Liu, J., Yao, P., Vahdatpour, A.,
  and Gligorijevic, D.
\newblock Data-efficient scaling-law discovery for recommendation systems via
  coupled hyperparameter scaling.
\newblock \emph{arXiv:2611.05643}, 2026.

\bibitem[Lee et~al.(2020)Lee, Perrone, Archambeau, and Seeger]{lee2020carbo}
Lee, E.~H., Perrone, V., Archambeau, C., and Seeger, M.
\newblock Cost-aware {B}ayesian optimization, 2020.
\newblock URL \url{https://arxiv.org/abs/2003.10870}.

\bibitem[Li et~al.(2025{\natexlab{a}})Li, Zheng, Wang, Ding, Wang, Wang,
  Xuyang, Ding, Zhou, Zhang, and Jiang]{li-neurips25a}
Li, H., Zheng, W., Wang, Q., Ding, Z., Wang, H., Wang, Z., Xuyang, S., Ding,
  N., Zhou, S., Zhang, X., and Jiang, D.
\newblock Predictable scale ({Part II}) --- {Farseer}: A refined scaling law in
  {LLMs}.
\newblock In \emph{Advances in Neural Information Processing Systems},
  volume~38, 2025{\natexlab{a}}.

\bibitem[Li et~al.(2025{\natexlab{b}})Li, Zheng, Wang, Zhang, Wang, Xuyang,
  Fan, Ding, Wang, Ding, Zhou, Zhang, and Jiang]{li-arxiv25a}
Li, H., Zheng, W., Wang, Q., Zhang, H., Wang, Z., Xuyang, S., Fan, Y., Ding,
  Z., Wang, H., Ding, N., Zhou, S., Zhang, X., and Jiang, D.
\newblock Predictable scale: Part i -- optimal hyperparameter scaling law in
  large language model pretraining.
\newblock \emph{arXiv preprint arXiv:2503.04715}, 2025{\natexlab{b}}.

\bibitem[Li et~al.(2025{\natexlab{c}})Li, Kudugunta, and
  Zettlemoyer]{li-iclr25a}
Li, M., Kudugunta, S., and Zettlemoyer, L.
\newblock ({M}is){F}itting scaling laws: A survey of scaling law fitting
  techniques in deep learning.
\newblock In \emph{International Conference on Learning Representations},
  2025{\natexlab{c}}.

\bibitem[Li et~al.(2026)Li, Li, Lin, Sun, Talwalkar, and Yang]{li2026spendless}
Li, S., Li, S., Lin, H., Sun, W., Talwalkar, A., and Yang, Y.
\newblock Spend less, fit better: Budget-efficient scaling law fitting via
  active experiment selection.
\newblock In \emph{Conference on Language Modeling}, 2026.

\bibitem[McLeish et~al.(2025)McLeish, Kirchenbauer, Miller, Singh, Bhatele,
  Goldblum, Panda, and Goldstein]{mcleish-neurips25a}
McLeish, S., Kirchenbauer, J., Miller, D.~Y., Singh, S., Bhatele, A., Goldblum,
  M., Panda, A., and Goldstein, T.
\newblock Gemstones: A model suite for multi-faceted scaling laws.
\newblock In \emph{Advances in Neural Information Processing Systems},
  volume~38, 2025.

\bibitem[Mlodozeniec et~al.(2026)Mlodozeniec, Ablin, B{\'e}thune, Busbridge,
  Klein, Ramapuram, and Cuturi]{mlodozeniec-iclr26a}
Mlodozeniec, B., Ablin, P., B{\'e}thune, L., Busbridge, D., Klein, M.,
  Ramapuram, J., and Cuturi, M.
\newblock Completed hyperparameter transfer across modules, width, depth, batch
  and duration.
\newblock In \emph{International Conference on Learning Representations}, 2026.

\bibitem[Muennighoff et~al.(2025)Muennighoff, Rush, Barak, Le~Scao, Piktus,
  Tazi, Pyysalo, Wolf, and Raffel]{muennighoff-jmlr25a}
Muennighoff, N., Rush, A.~M., Barak, B., Le~Scao, T., Piktus, A., Tazi, N.,
  Pyysalo, S., Wolf, T., and Raffel, C.
\newblock Scaling data-constrained language models.
\newblock \emph{Journal of Machine Learning Research}, 26\penalty0
  (53):\penalty0 1--66, 2025.

\bibitem[Oh et~al.(2023)Oh, Naumann, Globerson, Saenko, Hardt, and
  Levine]{neurips23}
Oh, A., Naumann, T., Globerson, A., Saenko, K., Hardt, M., and Levine, S.
  (eds.).
\newblock \emph{Proceedings of the 36th International Conference on Advances in
  Neural Information Processing Systems ({N}eur{IPS}'23)}, 2023. Curran
  Associates.

\bibitem[Pfefferle et~al.(2025)Pfefferle, Hog, Purucker, and
  Hutter]{pfefferle-arxiv25a}
Pfefferle, A., Hog, J., Purucker, L., and Hutter, F.
\newblock nanotabpfn: A lightweight and educational reimplementation of tabpfn.
\newblock \emph{arXiv preprint arXiv:2511.03634}, 2025.

\bibitem[Pfisterer et~al.(2022)Pfisterer, Schneider, Moosbauer, Binder, and
  Bischl]{pfisterer-automl22a}
Pfisterer, F., Schneider, L., Moosbauer, J., Binder, M., and Bischl, B.
\newblock {YAHPO Gym} -- an efficient multi-objective multi-fidelity benchmark
  for hyperparameter optimization.
\newblock In Guyon, I., Lindauer, M., van~der Schaar, M., Hutter, F., and
  Garnett, R. (eds.), \emph{Proceedings of the First International Conference
  on Automated Machine Learning}. Proceedings of Machine Learning Research,
  2022.

\bibitem[Porian et~al.(2024)Porian, Wortsman, Jitsev, Schmidt, and
  Carmon]{porian-neurips24a}
Porian, T., Wortsman, M., Jitsev, J., Schmidt, L., and Carmon, Y.
\newblock Resolving discrepancies in compute-optimal scaling of language
  models.
\newblock In  \citet{neurips24}, pp.\  100535--100570.

\bibitem[Rakotoarison et~al.(2024)Rakotoarison, Adriaensen, Mallik, Garibov,
  Bergman, and Hutter]{rakotoarison-icml24a}
Rakotoarison, H., Adriaensen, S., Mallik, N., Garibov, S., Bergman, E., and
  Hutter, F.
\newblock In-context freeze-thaw bayesian optimization for hyperparameter
  optimization.
\newblock In Salakhutdinov, R., Kolter, Z., Heller, K., Weller, A., Oliver, N.,
  Scarlett, J., and Berkenkamp, F. (eds.), \emph{Proceedings of the 41st
  International Conference on Machine Learning ({ICML}'24)}, volume 251 of
  \emph{Proceedings of Machine Learning Research}. PMLR, 2024.

\bibitem[Ranzato et~al.(2021)Ranzato, Beygelzimer, Nguyen, Liang, Vaughan, and
  Dauphin]{neurips21}
Ranzato, M., Beygelzimer, A., Nguyen, K., Liang, P., Vaughan, J., and Dauphin,
  Y. (eds.).
\newblock \emph{Proceedings of the 34th International Conference on Advances in
  Neural Information Processing Systems ({N}eur{IPS}'21)}, 2021. Curran
  Associates.

\bibitem[Rasmussen \& Williams(2006)Rasmussen and Williams]{rasmussen2006gpml}
Rasmussen, C.~E. and Williams, C. K.~I.
\newblock \emph{{G}aussian Processes for Machine Learning}.
\newblock MIT Press, 2006.

\bibitem[Schram et~al.(2026)Schram, Hiller, Beck, and Cohn]{schram-arxiv26a}
Schram, V., Hiller, M., Beck, D., and Cohn, T.
\newblock Active budget allocation for efficient scaling law estimation via
  surrogate-guided pruning.
\newblock In \emph{Proceedings of the 43rd International Conference on Machine
  Learning}, volume 306 of \emph{Proceedings of Machine Learning Research},
  pp.\  108421--108453. PMLR, 2026.

\bibitem[Sengupta et~al.(2025)Sengupta, Goel, and
  Chakraborty]{sengupta-arxiv25a}
Sengupta, A., Goel, Y., and Chakraborty, T.
\newblock How to upscale neural networks with scaling law? a survey and
  practical guidelines, 2025.
\newblock URL \url{https://arxiv.org/abs/2502.12051}.

\bibitem[Sermaxhaj et~al.(2026)Sermaxhaj, Alipour, Sinani, Hog, Mallik,
  Adriaensen, Jitsev, and Stoll]{sermaxhaj-neurips26a}
Sermaxhaj, A., Alipour, N., Sinani, D., Hog, J., Mallik, N., Adriaensen, S.,
  Jitsev, J., and Stoll, D.
\newblock {ScAn-Bench}: Evaluating scaling analysis methodology.
\newblock In \emph{Advances in Neural Information Processing Systems}, 2026.

\bibitem[Snoek et~al.(2012)Snoek, Larochelle, and Adams]{snoek2012practical}
Snoek, J., Larochelle, H., and Adams, R.~P.
\newblock Practical {B}ayesian optimization of machine learning algorithms.
\newblock In \emph{Advances in Neural Information Processing Systems},
  volume~25, pp.\  2951--2959, 2012.

\bibitem[Sukthanker et~al.(2024)Sukthanker, Zela, Staffler, Klein, Purucker,
  Franke, and Hutter]{sukthanker-neurips24a}
Sukthanker, R.~S., Zela, A., Staffler, B., Klein, A., Purucker, L., Franke, J.
  K.~H., and Hutter, F.
\newblock Hw-gpt-bench: Hardware-aware architecture benchmark for language
  models.
\newblock In  \citet{neurips24}.

\bibitem[Swersky et~al.(2013)Swersky, Snoek, and Adams]{swersky2013mtbo}
Swersky, K., Snoek, J., and Adams, R.~P.
\newblock Multi-task {Bayesian} optimization.
\newblock In \emph{Advances in Neural Information Processing Systems},
  volume~26, pp.\  2004--2012. Curran Associates, Inc., 2013.

\bibitem[Swersky et~al.(2014)Swersky, Snoek, and Adams]{swersky2014freezethaw}
Swersky, K., Snoek, J., and Adams, R.~P.
\newblock Freeze-thaw {B}ayesian optimization, 2014.
\newblock URL \url{https://arxiv.org/abs/1406.3896}.

\bibitem[Tu et~al.(2022)Tu, Gandy, Kantas, and Shafei]{tu2022jesmo}
Tu, B., Gandy, A., Kantas, N., and Shafei, B.
\newblock Joint entropy search for multi-objective {B}ayesian optimization.
\newblock In \emph{Advances in Neural Information Processing Systems},
  volume~35, 2022.

\bibitem[Videau et~al.(2026)Videau, Youbi-Idrissi, Lopez-Paz, and
  Ahuja]{videau-arxiv26a}
Videau, M., Youbi-Idrissi, B., Lopez-Paz, D., and Ahuja, K.
\newblock Skaling: {Chinchilla}'s exponents meet {Kaplan}'s coupling, 2026.
\newblock URL \url{https://arxiv.org/abs/2608.07222}.

\bibitem[Wang \& Jegelka(2017)Wang and Jegelka]{wang2018mes}
Wang, Z. and Jegelka, S.
\newblock Max-value entropy search for efficient {B}ayesian optimization.
\newblock In \emph{Proceedings of the 34th International Conference on Machine
  Learning}, volume~70 of \emph{Proceedings of Machine Learning Research}, pp.\
   3627--3635. PMLR, 2017.

\bibitem[Yan et~al.(2021)Yan, White, Savani, and Hutter]{yan-neurips21a}
Yan, S., White, C., Savani, Y., and Hutter, F.
\newblock {NAS}-bench-x11 and the power of learning curves.
\newblock In  \citet{neurips21}, pp.\  22534--22549.

\bibitem[Yang et~al.(2021)Yang, Hu, Babuschkin, Sidor, Liu, Farhi, Ryder,
  Pachocki, Chen, and Gao]{yang-neurips21a}
Yang, G., Hu, E., Babuschkin, I., Sidor, S., Liu, X., Farhi, D., Ryder, N.,
  Pachocki, J., Chen, W., and Gao, J.
\newblock Tuning large neural networks via zero-shot hyperparameter transfer.
\newblock In  \citet{neurips21}.

\bibitem[Zela et~al.(2022)Zela, Siems, Zimmer, Lukasik, Keuper, and
  Hutter]{zela-iclr22a}
Zela, A., Siems, J., Zimmer, L., Lukasik, J., Keuper, M., and Hutter, F.
\newblock Surrogate {NAS} benchmarks: Going beyond the limited search spaces of
  tabular {NAS} benchmarks.
\newblock In \emph{The Tenth International Conference on Learning
  Representations ({ICLR}'22)}. ICLR, 2022.

\bibitem[Zhang et~al.(2026)Zhang, Wen, and
  Ma]{zhang2026configurationtoperformancescalinglawneural}
Zhang, H., Wen, K., and Ma, T.
\newblock Configuration-to-performance scaling law with neural ansatz, 2026.

\end{thebibliography}
\bibliographystyle{icml2027}

\newpage
\appendix
\onecolumn

\section{Evaluation Protocol}
\label{sec:metrics}
This section specifies the evaluation protocol of our experiments: the compute settings of each benchmark (Appendix~\ref{sec:app_compute}), and the relative regret, by which we judge every recommendation (Appendix~\ref{metrics:rel_regret}).

\subsection{Compute settings}
\label{sec:app_compute}
\cref{tab:compute} lists the compute settings of the experiments in \cref{sec:experiments}.

\begin{table}[ht]
  \centering
  \caption{Compute settings of the benchmarks, in training FLOPs. $C_{\min}$ is the lowest training compute of a configuration in the search space of our experiments, $C_{\max}=C_T/20$ the cap on the compute of each observed run, and $C_T$ the target compute. We evaluate total search budgets $C_{\text{search}}\in\{0.1, 0.25, 0.5, 0.75, 1, 2\}\,C_T$.}
    \label{tab:compute}
  \begin{tabular}{lcccc}
    \toprule
    Benchmark & $C_{\min}$ & $C_{\max}=C_T/20$ & $C_T$ & $C_{\text{search}}$ \\
    \midrule
    ScAn-Bench-LLM & $2.5\times10^{16}$ & $1.0\times10^{19}$ & $2.0\times10^{20}$ & $2.0\times10^{19}$--$4.0\times10^{20}$ \\
    ScAn-Bench-VLM & $3.6\times10^{13}$ & $2.0\times10^{16}$ & $4.0\times10^{17}$ & $4.0\times10^{16}$--$8.0\times10^{17}$ \\
    ScAn-Bench-TFM & $8.5\times10^{10}$ & $2.8\times10^{14}$ & $5.6\times10^{15}$ & $5.6\times10^{14}$--$1.1\times10^{16}$ \\
    \bottomrule
  \end{tabular}
\end{table}

\subsection{Relative regret}
\label{metrics:rel_regret}
We evaluate the configuration $\hat{\boldsymbol{\lambda}}_T$ that a method recommends at the target compute $C_T$ on the surrogate benchmark, and report its relative regret
\begin{equation}
  r(\hat{\boldsymbol{\lambda}}_T) = \frac{L(\hat{\boldsymbol{\lambda}}_T) - L^\star}{L^\star},
\end{equation}
where $L^\star$ is the optimal loss at $C_T$. Dividing by $L^\star$ makes the regret comparable across benchmarks, whose losses differ in scale. Finding $L^\star$ exactly would require evaluating the search space exhaustively at $C_T$, which is infeasible for the search spaces we study. We therefore approximate it on a dense pool of configurations whose cost lies close to $C_T$: we query the surrogate benchmark for the loss of each configuration in the pool, take the configuration with the lowest loss as the optimum, and its loss as $L^\star$.

\section{Baselines}
\label{app:baselines}
We build on the implementations of both baselines in ScAn-Bench~\cite{sermaxhaj-neurips26a}, with one correction to \emph{CARBS}.

\paragraph{CARBS.}
We use the original implementation of \emph{CARBS}~\cite{fetterman-arxiv23a} at the same commit and with the same settings as ScAn-Bench~\cite{sermaxhaj-neurips26a}: an initial search radius of $0.3$, four random runs before the \emph{GP} is used, no resampling, and a maximum suggestion cost of $C_T/20$. We make one correction. \emph{CARBS} treats configurations that it has suggested but not yet observed as pending, and fills in their losses with predictions of its model, so that it does not suggest them again. It removes a configuration from this set only when the result is reported together with the identifier of its suggestion. As the implementation of ScAn-Bench does not pass this identifier back, every configuration remains pending after its evaluation, and the model of \emph{CARBS} is fitted to both the observed and a predicted loss at each of them. Our implementation rebuilds \emph{CARBS} from the evaluated runs before each suggestion, so that only runs that are still being evaluated are pending.
\paragraph{Random Search.}
Random search (\emph{RS}) samples configurations independently and uniformly at random from the part of the search space below the per-run cap. 

\section{Details of ScAn-BO}
\label{app:algorithm}
This section provides the details of how ScAn-BO selects its runs (\cref{sec:scaling_acquisition}).

\subsection{Acquisition}
\label{app:acq}
\paragraph{Bound on the loss of a run.}
In \cref{eq:ig}, we condition on $f(\boldsymbol{\lambda})\ge f^\star_T$, also for runs far cheaper than $C_T$. This follows from the problem statement (\cref{eq:full_scan}): every run that we can observe also satisfies $C(\boldsymbol{\lambda})\le C_T$, so its loss cannot be lower than the optimal one. The bound is an approximation, as $f^\star_T$ is the minimum over the finite set $\Lambda_T$, which represents all configurations with $C(\boldsymbol{\lambda})\le C_T$. We choose its candidates close to $C_T$, as the lowest achievable loss falls with compute.

\paragraph{Cost weighting and acquisition.}
The information gain is divided by a normalized log cost,
\begin{equation}
  c_{\mathrm{norm}}(\boldsymbol{\lambda})=
  \frac{\max\bigl\{\log_{10}\bigl(C(\boldsymbol{\lambda})/C_{\min}\bigr),0\bigr\}+\delta}{\log_{10}(C_{\max}/C_{\min})+\delta},
  \label{eq:cnorm-app}
\end{equation}
where $C_{\min}$ is the cost of the cheapest configuration in the search space, $C_{\max}$ the per-run cap, and the offset $\delta>0$ bounds how much more weight cheap runs receive than expensive ones. The next
configuration maximizes the cost-weighted gain among candidates no more
expensive than the per-run cap $C_{\max}$:
\begin{equation}
  \boldsymbol{\lambda}_{n+1}=
  \operatorname*{arg\,max}_{\boldsymbol{\lambda}:\,C(\boldsymbol{\lambda})\le C_{\max}}
  \frac{\max\{\mathrm{IG}_T(\boldsymbol{\lambda}),0\}}{c_{\mathrm{norm}}(\boldsymbol{\lambda})}.
  \label{eq:acq-app}
\end{equation}
Clipping at zero removes negative estimates, which can arise from the Monte Carlo estimation and the approximate bound, while the exact information gain is non-negative.
\section{Details of ScAn-Bench-TFM}
This section complements \cref{sec:tfm_scan_bench} with the search space of ScAn-Bench-TFM, and the evaluation of its surrogate.

\subsection{Search Space}
\cref{tab:tfm_space_scan} lists the two hyperparameters and five scale parameters of ScAn-Bench-TFM.

\begin{table}[ht]
\centering
\caption{Search space of ScAn-Bench-TFM. The 3,288 trained configurations span $1.1\times10^{10}$ to $1.1\times10^{17}$ FLOPs.}
\label{tab:tfm_space_scan}
\begin{tabular}{lccc}
\toprule
Parameters & Type & Range / Set & Sampling \\ \midrule
\multicolumn{4}{l}{\textit{Hyperparameters}} \\
Learning rate        & Continuous & $[10^{-4},\, 5 \times 10^{-2}]$   & log-uniform \\
Effective batch size & Discrete   & $\{16, 32, 64, 128, 256\}$        & uniform \\ \midrule
\multicolumn{4}{l}{\textit{Scale parameters}} \\
Total cells          & Discrete   & $[2^{20},\, 2^{35}]$              & log-uniform \\
Embedding size       & Discrete   & $\{4, 8, 16, 32, 64, 128, 256\}$  & uniform \\
Number of layers     & Discrete   & $\{2, 4, 8, 16, 32\}$             & uniform \\
Max.\ features       & Discrete   & $\{32, 64, 128\}$                 & uniform \\
Max.\ datapoints     & Discrete   & $\{128, 256, 512\}$               & uniform \\
\bottomrule
\end{tabular}
\end{table}
\subsection{Surrogate Evaluation}
\label{app:tfm_surrogate}
As in ScAn-Bench, we compare five regression models: TabPFN-3.5~\citep{jäger2026tabpfn35technicalreport}, AutoGluon~\citep{erickson-arxiv20a}, an ensemble of XGBoost models~\citep{chen-kdd16a} (Ensemble XGBoost), an ensemble of LightGBM models~\citep{ke-neurips17a} (Ensemble LightGBM), and the mixed ensemble of ScAn-Bench (Ensemble Mix), which combines linear and ridge regression, random forests, XGBoost, and LightGBM.

We evaluate each model in 5-fold cross-validation over configurations. Each fold holds out 20\% of the 3,288 configurations, together with all of their checkpoints, so no learning curve is split between training and test data. To make every fold cover the whole range of compute, we group the configurations by the quartiles of their total training FLOPs and stratify the folds by these groups. On all checkpoints of the held-out configurations (about 6,100 per fold), we compute the RMSE of the predicted loss (on its original scale) and its Spearman rank correlation with the observed loss, and report the mean and standard deviation over the five folds (\cref{tab:model_performance_main}). TabPFN-3.5 is the most accurate on both metrics, so we use it as the surrogate in all experiments on ScAn-Bench-TFM: it provides the losses of the runs that a method observes, of the configuration it recommends, and of the pool from which $L^\star$ is computed (Appendix~\ref{sec:metrics}).

\end{document}